\pdfoutput=1
\documentclass[letterpaper]{article} %
\usepackage{aaai2027} %
\nocopyright
\usepackage[hyphens]{url} %
\usepackage{graphicx} %
\usepackage{natbib} %
\usepackage{caption} %
\usepackage{algorithm}
\usepackage{algorithmic}
\usepackage{booktabs}
\usepackage{tabularx}
\newcolumntype{C}{>{\centering\arraybackslash}X}
\usepackage{amsmath}
\usepackage{amssymb}
\newcommand{\compass}{COMPASS}
\newcommand{\Dprobe}{\mathcal{P}}
\newcommand{\lact}{\lambda_{\mathrm{a}}}
\newcommand{\lcri}{\lambda_{\mathrm{c}}}
\newcommand{\lenc}{\lambda_{\mathrm{e}}}

\newtheorem{proposition}{Proposition}

\title{Where Does Forgetting Live in Actor--Critic? Component-Wise Diagnosis and Targeted Protection in Continual Reinforcement Learning}
\author{
    Kisung Shin\textsuperscript{\rm 1},
    Chang-Hoon Jeong\textsuperscript{\rm 2},
    Hanwool Sul\textsuperscript{\rm 1},
    Byoung-Tak Zhang\textsuperscript{\rm 1,\rm 2}\corresponding
}
\affiliations{
    \textsuperscript{\rm 1}Interdisciplinary Program in Artificial Intelligence, Seoul National University\\
    \textsuperscript{\rm 2}Department of Computer Science and Engineering, Seoul National University\\
    \{virtualkss, kevinjeong, kangsul, btzhang\}@snu.ac.kr
}

\begin{document}

\maketitle

\begin{abstract}
Reinforcement learning agents that learn tasks in sequence tend to overwrite what they learned before. Most existing methods prevent this by deciding in advance what to protect, such as every weight equally or only the actor. However, whether such a fixed choice matches how the agent is actually forgetting has rarely been examined. To examine this, we probe the actor, the critic, and the shared encoder of actor--critic agents throughout continual training. We find that forgetting is far from uniform. The critic's value error rises first, the policy's divergence follows, and the shared representation still encodes past-task information after task performance has collapsed. Yet when the same protection budget is placed on one component at a time, protecting the actor preserves past-task performance and protecting the critic preserves the least. Guided by these findings, we introduce \compass{} (Component-wise Protection Assignment). During training, \compass{} measures how far each component has moved from what it learned on past tasks and spends a single function-space protection budget accordingly. Across task sequences with reward, dynamics, and observation shifts, \compass{} preserves past-task performance as well as the best hand-picked protection while learning new tasks about as quickly as an unprotected agent. Moreover, \compass{} outperforms methods that protect only the actor when training steps per task are limited and the next goal conflicts with the protected goals.
\end{abstract}

\begin{links}\link{Code}{https://github.com/KisungShin-SNU/compass}\end{links}

\section{Introduction}
\label{sec:intro}

\begin{figure}[t!]
\centering
\includegraphics[width=\columnwidth]{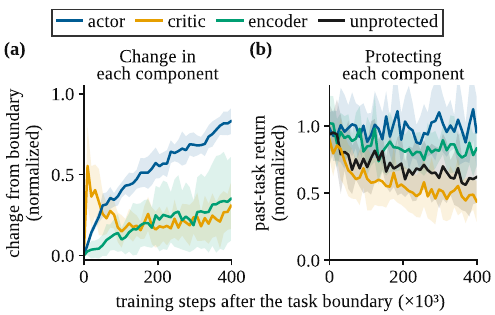}
\caption{Change and protection of each component in continual reinforcement learning with observation shifts across tasks (MinAtar-Perm). (a)~Without protection, the critic changes first. (b)~When one component is protected, protecting the actor yields the highest past-task return and protecting the critic yields the lowest. Curves and shading show the mean and standard deviation over 10 seeds.}
\label{fig:teaser}
\end{figure}

An agent that learns a sequence of tasks with a single fixed-capacity network overwrites the solutions to earlier tasks, a problem known as \emph{catastrophic forgetting} \citep{mccloskey1989catastrophic,french1999catastrophic}. Continual reinforcement learning (RL) aggravates this problem because the agent's own behavior controls its data: once the agent adapts to a new task, its training data no longer contain any signal that preserves the past-task solutions \citep{khetarpal2022towards,anand2023prediction}. For this reason, a common approach is to add a regularization term to the learning objective that penalizes deviation from what the agent learned on past tasks. In an actor--critic agent, such a term can protect three components: the actor, the critic, and the encoder they share. Existing methods decide in advance what to protect: all parameters weighted by a fixed importance estimate \citep{kirkpatrick2017overcoming,zenke2017continual,aljundi2018memory}, only the actor as in policy distillation \citep{rusu2016policy,ahn2024reset}, or every layer alike \citep{ash2020warm,kumar2023maintaining}. However, whether the component chosen in advance is the one that actually needs protection has received little attention.

In this paper, we investigate this question for agents trained with standard proximal policy optimization (PPO) \citep{schulman2017proximal}, in which the actor and the critic share an encoder, on task sequences with known task boundaries. To observe how each component changes as the agent forgets, we monitor the value error of the critic, the policy divergence of the actor, and the linear-probe score of the encoder on stored past-task states, using them as the \emph{sensors} of the three components. To identify which component should be protected, we then protect one component at a time under the same protection budget and compare the resulting past-task returns. Interestingly, the component whose sensor changes first differs from the component whose protection is most effective (Figure~\ref{fig:teaser}). The value error of the critic usually rises first, whereas the probe score of the encoder barely changes even after the past-task return has collapsed. Nevertheless, protecting the actor yields the highest past-task return, and protecting the critic yields the lowest.

These findings indicate that the three components change in different ways as the agent forgets and that the sensors make these changes observable during training. Guided by these findings, we propose \compass{} (Component-wise Protection Assignment), which allocates protection across the three components during training according to their sensors. Specifically, \compass{} uses a regularization term on the outputs of each component as its \emph{anchor} and divides a single protection budget among the three anchors. The share of each anchor is determined by the \emph{deviation level} of its component, which \compass{} computes from the sensor, so that a component that has deviated further from what it learned on past tasks receives more protection.

To examine the robustness of these findings and of \compass{} across diverse continual RL settings, we conduct experiments on four task sequences that differ in the type of task shift: the reward, the dynamics, the observations, or all three change across tasks. The findings above hold in all four sequences. Without being told what to protect, \compass{} places most of its protection budget on the actor and preserves past-task performance as well as the best hand-picked protection, while learning new tasks about as quickly as an unprotected agent. Moreover, \compass{} can handle cases in which always protecting the actor prevents the agent from learning a new task. When training steps per task are limited and the next goal conflicts with the protected goals, \compass{} moves part of its protection budget away from the actor anchor and outperforms methods that protect only the actor.

\paragraph{Contributions.}
\begin{itemize}
\item We present a component-level analysis of forgetting in actor--critic agents and show that the component in which change is observed first differs from the component whose protection is most effective: the value error of the critic rises first, yet protecting the actor is the most effective and protecting the critic is the least.
\item We explain this difference with a theoretical analysis based on standard results, which shows that the loss of past-task return is bounded by the policy divergence of the actor alone and motivates allocating protection according to deviation levels.
\item We propose \compass{}, which allocates a single protection budget across the three components during training according to their deviation levels, and we characterize the conditions under which it outperforms methods that protect only the actor.
\end{itemize}

\section{Related Work}
\label{sec:related}

\paragraph{Catastrophic forgetting and continual RL.}
Forgetting under sequential training is classical \citep{mccloskey1989catastrophic,french1999catastrophic}, and continual RL adds nonstationary data distributions controlled by the agent itself \citep{khetarpal2022towards}. \citet{anand2023prediction} show that value estimates learned by temporal-difference (TD) methods forget past tasks once the agent trains on a new task, so forgetting in an actor--critic agent can occur in the critic as well as in the policy. \citet{wolczyk2022disentangling} study how the components of soft actor--critic (SAC; \citealp{haarnoja2018sacapps}) affect transfer on the Continual World benchmark \citep{wolczyk2021continual} and find that regularizing the critic typically does not help and can even hurt, which supports regularizing only the actor. However, few studies examine which component changes first as the agent forgets or compare the protection of each component in on-policy agents. We address these questions for forgetting rather than forward transfer, mainly in on-policy PPO.

\paragraph{What existing methods protect.}
Weight-space regularization such as elastic weight consolidation (EWC; \citealp{kirkpatrick2017overcoming}) constrains parameters, uniformly \citep{li2018explicit} or weighted by an importance estimate \citep{zenke2017continual,aljundi2018memory}, while distillation-based methods constrain input--output behavior \citep{li2017learning,schwarz2018progress,kaplanis2019policy,zhang2023replay}. In RL, such methods often distill the policy \citep{rusu2016policy,rolnick2019experience}: behavioral-cloning distillation (BC-distill) keeps the current policy close to the stored past policy on stored states, and reset-and-distill (R\&D; \citealp{ahn2024reset}) learns each new task with a reset network and distills the resulting policy into a separate network. \citet{wolczyk2024finetuning} show that function-space losses preserve pretrained capability during RL fine-tuning, and \citet{shenfeld2026razor} argue that online RL forgets less than supervised fine-tuning because it stays closer to the base policy in Kullback--Leibler (KL) divergence. \compass{} also protects each component in function space. Architectural methods such as Progressive Networks and CompoNet avoid interference by adding or partitioning network capacity \citep{rusu2016progressive,mallya2018packnet,malagon2024componet,zheng2025ssde,ckarl2025}. All of these methods decide in advance what to protect. In contrast, \compass{} divides a protection budget among the actor, the critic, and the encoder during training according to how far each component has deviated from what it learned on past tasks. To our knowledge, no prior method allocates protection among these components during training.

\paragraph{Loss of plasticity.}
Another line of work studies the loss of plasticity, in which a network trained on nonstationary data gradually loses its ability to learn from new data \citep{nikishin2022primacy,sokar2023dormant,lyle2023understanding,dohare2024loss,tang2024churn,tang2025cchain,chung2024parseval,neuronlevel2025}. Proposed remedies include L2 regularization toward the initialization (L2-init; \citealp{kumar2023maintaining}), shrink-and-perturb with layer normalization (S\&P+LN; \citealp{ash2020warm,juliani2024study}), and TRAC \citep{muppidi2024trac}. Because protection can reduce plasticity, we also compare \compass{} with these methods and examine whether it slows the learning of new tasks. In PPO, \citet{moalla2024no} monitor the representation during training and show that its collapse degrades the trust region and leads to the collapse of the actor. Like this work, we monitor the agent during training, but we do so on stored past-task states and for each of the actor, the critic, and the encoder, because we ask how each component changes as the agent forgets.

\section{Problem Setting and Notation}
\label{sec:setting}

\paragraph{Tasks and agent.}
An agent faces a sequence of tasks $T_1, \dots, T_N$, each a Markov decision process with discount factor $\gamma$, sharing state and action spaces within a sequence. Training on one task is a \emph{segment}, and the change from one task to the next is a \emph{task boundary}. Task boundaries are known, as in task-incremental continual RL \citep{wolczyk2021continual}. The agent may store a bounded amount of data for each task but keeps no replay buffer of transitions, and it trains on a task only during that task's own segments. The agent trains with PPO, and its three components share one network: an encoder $\phi$ feeds a linear actor head $h_{\mathrm{a}}$ and a linear critic head $h_{\mathrm{c}}$, so that $\pi = h_{\mathrm{a}} \circ \phi$ and $V = h_{\mathrm{c}} \circ \phi$.

\paragraph{Retention.}
We measure forgetting by the past-task return that the agent achieves after training on later tasks. Returns are evaluated deterministically, with the agent taking the mean or most probable action. Performance on a past task $i$ is reported as a normalized return
$\rho_i = \mathrm{clip}\!\left((R - R^{\mathrm{rand}}_i)/\max(R^{*}_i - R^{\mathrm{rand}}_i,\, 0.1),\, -1,\, 2\right)$,
where $R$ is the return under evaluation on task $i$, $R^{*}_i$ is the agent's own return at the most recent boundary of task $i$, and $R^{\mathrm{rand}}_i$ a random-policy baseline. A value of $1$ means that the return at the boundary is fully retained, $0$ means forgetting down to the random baseline, and values above $1$ mean backward transfer. We call $\rho$ \emph{retention} and the unnormalized $R$ the \emph{raw} past-task return.

\paragraph{Stored data.}
At each task boundary the agent stores the same data for every method we evaluate: a \emph{snapshot} of the model and optimizer state, and a set $\Dprobe_i$ of \emph{stored states} collected by the boundary policy, annotated with the snapshot's action distributions, discounted Monte Carlo returns $G_i(s)$, and encoder features $\phi^{\mathrm{snap}}_i(s)$.

\paragraph{Component sensors.}
A \emph{sensor} is a quantity computed during training on the stored states of a past task to monitor one component. For every past task $i$, the sensors are computed on a fixed subset $\hat\Dprobe_i \subset \Dprobe_i$ of its stored states. The actor's sensor is the policy divergence $\mathrm{polKL}_i = \tfrac{1}{\lvert\hat\Dprobe_i\rvert}\sum_{s} \mathrm{KL}(\pi^{\mathrm{snap}}_i(\cdot|s) \,\Vert\, \pi_t(\cdot|s))$, which measures how far the current policy has moved from the boundary policy. The critic's sensor is the value error $\mathrm{valMSE}_i = \tfrac{1}{\lvert\hat\Dprobe_i\rvert}\sum_{s} (V_t(s) - G_i(s))^2$, which measures how well the critic still predicts the returns of the past task. We use these returns as the reference because the true value function of the boundary policy is unknown. Both sensors use the current encoder, so a change of the encoder also changes them. The encoder's sensor is the mean score $s_i$ of \emph{linear probes} that predict the stored actions and Monte Carlo returns from the features of the current encoder, which measures whether the representation still contains this information. We examine each sensor through its change from the value at the most recent boundary of task $i$, marked by the superscript $0$: $\mathrm{polKL}_i$ for the actor, $\mathrm{valMSE}_i - \mathrm{valMSE}_i^{0}$ for the critic, and $s_i^{0} - s_i$ for the encoder. The actor needs no boundary value because the policy divergence is zero at the boundary by construction. This change measures how far a component has moved, on past-task states, away from what it learned before the boundary. The sensors show which components have changed in ways that can reduce the past-task return.

\paragraph{Anchors and protection budget.}
An \emph{anchor} is a regularization term that penalizes one component's deviation from a \emph{target} stored at the boundary. There are three anchors, indexed by $m \in \{\mathrm{a}, \mathrm{c}, \mathrm{e}\}$ for actor, critic, and encoder. For a stored state $s$ of past task $i$, they are
\begin{equation}
\begin{split}
&\ell_{\mathrm{a}}(s) = \mathrm{KL}\!\left(\pi^{\mathrm{snap}}_i(\cdot|s) \,\Vert\, \pi(\cdot|s)\right),\\
&\ell_{\mathrm{c}}(s) = \left(V(s) - G_i(s)\right)^2, \quad \ell_{\mathrm{e}}(s) = \lVert \phi(s) - \phi^{\mathrm{snap}}_i(s) \rVert^2 .
\end{split}
\label{eq:anchors}
\end{equation}
The targets are the stored action distributions for the actor, the stored Monte Carlo returns for the critic, and the stored features for the encoder. For the actor and the critic, the anchor is the per-state form of the sensor: averaged over $\hat\Dprobe_i$, $\ell_{\mathrm{a}}$ and $\ell_{\mathrm{c}}$ equal $\mathrm{polKL}_i$ and $\mathrm{valMSE}_i$. The encoder differs: its sensor is a linear-probe score, while its anchor $\ell_{\mathrm{e}}$ is a feature distance. \emph{Protection} adds the anchors to the PPO loss,
\begin{equation}
L = L_{\mathrm{PPO}} + \lact\,\bar\ell_{\mathrm{a}} + \lcri\,\bar\ell_{\mathrm{c}} + \lenc\,\bar\ell_{\mathrm{e}},
\label{eq:loss}
\end{equation}
with $\bar\ell_m$ the mean over a minibatch of states sampled from the stored states of past tasks. An agent trained with $L_{\mathrm{PPO}}$ alone is the \emph{unprotected agent}. The \emph{protection budget} is the total weight $\kappa = \sum_m \lambda_m$, and the \emph{share} of anchor $m$ is $\lambda_m/\kappa$. Two configurations have \emph{matched budgets} when they use the same $\kappa$. \emph{Actor-only}, \emph{critic-only}, and \emph{encoder-only} protection place the entire budget on one anchor. Each anchor is a loss on the whole network from input to output, so its gradient also updates the shared encoder. A name such as actor-only protection refers to the anchor that receives the budget. Because the anchors penalize outputs, this protection acts in \emph{function space}, whereas a penalty on parameter change acts in \emph{weight space}.

\section{Component-Level Analysis of Forgetting}
\label{sec:anatomy}

\subsection{Experimental Setup}
\label{sec:protocol}

\paragraph{Task sequences.}
To check whether our findings hold across kinds of task shift, we use four sequences that differ in what shifts between tasks. Each sequence has four tasks, which the agent visits twice in a fixed order (eight segments). \textbf{FourRooms} moves the goal in a $9{\times}9$ GridWorld (reward shift; \citealp{sutton1999between}). \textbf{Walker} scales the gravity of Walker2d by $1.0$, $0.6$, and $1.4$ in three tasks and its mass by $1.5$ in the fourth (dynamics shift; \citealp{todorov2012mujoco}). \textbf{MinAtar} switches among four games, which changes the observations, rewards, and dynamics together \citep{young2019minatar}. \textbf{MinAtar-Perm} (M.-Perm in tables) applies a different fixed permutation of the observation channels to one game in each task (observation shift). The training steps per task are 80k, 300k, 400k, and 400k, respectively, and the architectures, the amounts of stored data, and the settings of the sensors are given in the appendix.

\paragraph{Evaluation.}
After training, we evaluate the final checkpoint on each past task with 10 episodes and average $\rho$ over the past tasks. We aggregate scores over 10 training seeds by the interquartile mean (IQM) and compare two methods by the seed-paired probability of improvement $P$ \citep{agarwal2021deep}. Three checks accompany $\rho$. (i)~\emph{Expert-normalized retention} replaces $R^{*}_i$ in the denominator with the return of a single-task expert, so that a configuration cannot reach a high $\rho$ by learning little before the boundary. (ii)~We report raw past-task returns next to $\rho$ because they involve no normalization, and we compare them only within a sequence. (iii)~\emph{Plasticity} is measured as the area under the new-task training curve (AUC). A configuration that learns little of the new tasks can reach a high $\rho$ by keeping its old behavior. We call a configuration \emph{degenerate} when its AUC is below half of the unprotected agent's or when at least 3 of 10 seeds show no improvement within a segment, and we report it but exclude it from retention rankings.

\subsection{Order of Component Changes}
\label{sec:emp}

\begin{figure}[t]
\centering
\includegraphics[width=\columnwidth]{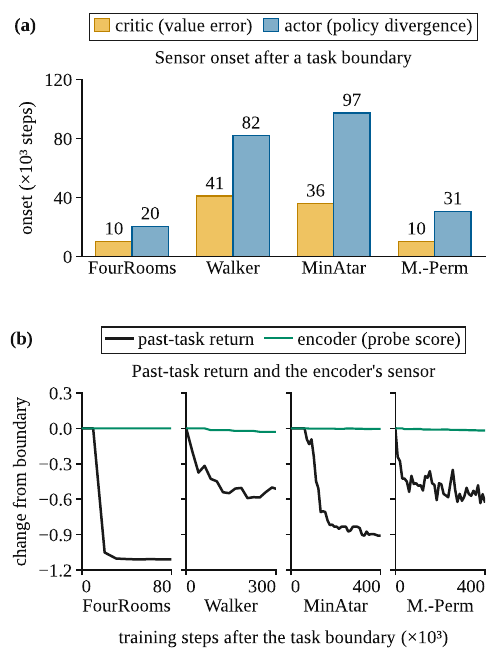}
\caption{The unprotected agent after a task boundary (10 seeds per sequence). (a)~Median onset of the critic's and the actor's sensors. (b)~Median change of the past-task return and of the encoder's sensor in the segments in which the normalized return on the task just left falls from above 0.7 to below 0.5.}
\label{fig:diag}
\end{figure}

To see how each component changes as the agent forgets, we compute the sensors of the unprotected agent every 10 PPO updates, which is about 10k training steps (20k on Walker). Figure~\ref{fig:diag} summarizes the results.

\begin{table}[t]
\centering
{\setlength{\tabcolsep}{1.5pt}
\small
\begin{tabular*}{\columnwidth}{@{\extracolsep{\fill}}lcccccccc@{}}
\toprule
 & \multicolumn{2}{c}{FourRooms} & \multicolumn{2}{c}{Walker} & \multicolumn{2}{c}{MinAtar} & \multicolumn{2}{c}{M.-Perm} \\
\cmidrule(lr){2-3}\cmidrule(lr){4-5}\cmidrule(lr){6-7}\cmidrule(lr){8-9}
Protection & $\rho$ & raw & $\rho$ & raw & $\rho$ & raw & $\rho$ & raw \\
\midrule
Actor only & \textbf{1.00} & \textbf{0.94} & \textbf{0.98} & \textbf{1776} & \textbf{1.17} & \textbf{7.05} & \textbf{1.02} & \textbf{59.7} \\
Encoder only & \textbf{1.00} & \textbf{0.94} & 0.78 & 558 & 0.72 & 4.97 & 0.79 & 46.2 \\
Critic only & $-0.10$ & $-0.50$ & 0.61 & 368 & 0.49 & 1.54 & 0.42 & 21.6 \\
\midrule
Unprotected & $-0.12$ & $-0.50$ & 0.69 & 604 & 0.37 & 0.84 & 0.63 & 41.4 \\
\bottomrule
\end{tabular*}}
\caption{Retention $\rho$ and raw past-task return when one component is protected at a time with protection budget $\kappa{=}0.3$~(IQM, $n{=}10$).}
\label{tab:corner}
\end{table}

\paragraph{Value error rises first.}
Because the sensors of the actor and the critic have different units, we compare when they start to rise after a task boundary on the task that the agent has just left. The \emph{onset} of a sensor is the first time at which its increase from the start of the segment exceeds 20\% of its range within the segment. In every sequence, value error rises before policy divergence at more than half of the boundaries and has the earlier median onset (Figure~\ref{fig:diag}a).

\paragraph{The encoder's sensor barely changes.}
While the past-task return falls, the encoder's sensor stays close to its boundary value (Figure~\ref{fig:diag}b). The features of the current encoder therefore still predict the stored actions and returns as well as at the boundary, and the loss of past-task return comes from changes in the components' outputs.

\subsection{Single-Component Protection}
\label{sec:emp-protect}

We next compare actor-only, critic-only, and encoder-only protection to test whether protecting the critic, whose sensor rises first, best preserves past-task return (Table~\ref{tab:corner}). Protecting the critic retains the least past-task return of the three in every sequence, and on MinAtar-Perm it retains less than the unprotected agent ($P(\text{critic}{>}\text{unprotected}) < 0.01$). Protecting the actor retains the most past-task return in every sequence. Protecting the encoder retains past-task return fully on FourRooms, as protecting the actor does, but on the other three sequences it retains less than protecting the actor. Together, these results show that the component that changes first (the critic) differs from the component whose protection best preserves past-task return (the actor).

\begin{figure}[t]
\centering
\includegraphics[width=\columnwidth]{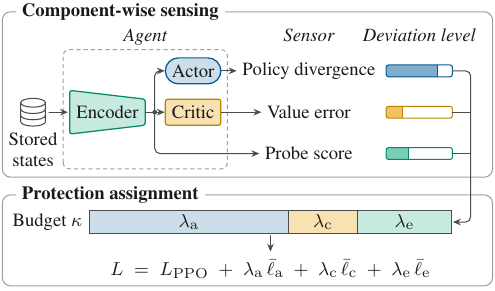}
\caption{Overview of \compass{} (Component-wise Protection Assignment). The sensors give a deviation level for each component, and the protection budget $\kappa$ is divided among the three anchors according to these levels.}
\label{fig:overview}
\end{figure}

\section{Theoretical Analysis}
\label{sec:account}

We now explain the two findings of Section~\ref{sec:anatomy}: value error rises first, and protecting the actor retains the most past-task return while protecting the critic retains the least. The proofs and derivations are in the appendix with their~\mbox{assumptions}.

\paragraph{Why value error rises first.}
The policy divergence is measured from the boundary policy, so it is at its minimum of zero at a task boundary and grows only quadratically with a small change of the parameters. In contrast, the critic is trained by regression onto value targets that the new task changes, so from the first update its outputs on the stored states move away from the stored returns at a rate proportional to the change of the targets. This difference explains why value error tends to rise before policy divergence. Its early rise reflects the critic fitting the value targets of the new~task.

\paragraph{Why actor protection is effective.}
A standard policy-performance bound \citep{kakade2002approximately,schulman2015trust,achiam2017constrained} limits the loss of past-task return by the divergence of the current policy from the \mbox{boundary}~policy.
\begin{proposition}[Bound on the loss of past-task return]
\label{prop:bound}
Let $J_i(\pi)$ be the expected discounted return on task $i$ of a policy $\pi$ that samples its actions, $d_i^{\mathrm{snap}}$ the normalized discounted state distribution of $\pi^{\mathrm{snap}}_i$ on task $i$, $A_i^{\mathrm{snap}}$ its advantage function, and $C_i = \max_{s,a}\lvert A_i^{\mathrm{snap}}(s,a)\rvert < \infty$. For any policy $\pi$,
\begin{equation}
J_i(\pi^{\mathrm{snap}}_i) - J_i(\pi) \le \tfrac{2C_i}{(1-\gamma)^2}\sqrt{\tfrac{1}{2}\mathbb{E}_{d_i^{\mathrm{snap}}}\!\!\left[\mathrm{KL}\!\left(\pi^{\mathrm{snap}}_i\Vert\pi\right)\right]}.
\label{eq:bound}
\end{equation}
\end{proposition}

The states in $\Dprobe_i$ are collected by the boundary policy, so they sample its visitation distribution. The mean of the actor anchor of Eq.~\eqref{eq:anchors} over $\Dprobe_i$ is then a Monte Carlo estimate of the expectation in Eq.~\eqref{eq:bound} up to the discount weighting of $d_i^{\mathrm{snap}}$. Minimizing the actor anchor therefore minimizes an upper bound on the loss of past-task return. The bound depends only on the policy, so a small actor anchor limits this loss whatever the critic's value error is. This explains why protecting the actor retains the most past-task return in~Table~\ref{tab:corner}.

\paragraph{Why critic protection is not effective.}
The critic anchor constrains the critic's outputs and places no constraint on the policy's outputs on past-task states, so it does not limit the divergence in Eq.~\eqref{eq:bound}. The critic anchor also changes the value estimates from which PPO computes advantages. Consider a state that receives both the value loss of the new task, with target $y^{\mathrm{new}}$ and coefficient $c_v$, and the critic anchor with weight $\lcri$. Ignoring function approximation, the sum of the two losses at this state is minimized at
\[
V^{*} = \frac{y^{\mathrm{new}} + r\, G_i}{1 + r}, \qquad r = \lcri / c_v ,
\]
which is shifted from the new task's target toward the stored return of the past task. This bias enters every residual of generalized advantage estimation (GAE; \citealp{schulman2016high}) and thus the policy gradient of the new task, and it grows with the weight $\lcri$. Protecting the critic is therefore not effective: it biases the learning of the new task and does not limit the loss of past-task return. This explains why it retains the least past-task return in Table~\ref{tab:corner}.

\begin{algorithm}[t]
\caption{\compass{} (one task segment)}
\label{alg:compass}
\textbf{Input}: budget $\kappa$; stored snapshots and states of past tasks\\
\textbf{Parameter}: cadence $K{=}10$; uniform mixing $0.1$\\
\textbf{Output}: updated encoder, actor, critic
\begin{algorithmic}[1]
\STATE At the boundary: store snapshot and states; record the boundary values of the sensors; $\lambda_m \leftarrow 0$.
\FOR{each PPO update $t$}
\STATE On each minibatch: sample 256 stored states; optimize Eq.~\eqref{eq:loss}.
\IF{$t \bmod K = 0$}
\STATE Compute $\mathrm{polKL}_i$, $\mathrm{valMSE}_i$ on the fixed subsample of each past task $i$ (probe scores at a coarser cadence, carried forward in between).
\STATE Compute the deviation levels $\hat D_m$ (Eq.~\eqref{eq:level}) and the shares $\hat f_m$ (Eq.~\eqref{eq:share}); $\lambda_m \leftarrow \kappa \hat f_m$.
\ENDIF
\ENDFOR
\end{algorithmic}
\end{algorithm}

\section{\compass{}: \mbox{Component-wise Protection Assignment}}
\label{sec:method}

\compass{} trains with the loss of Eq.~\eqref{eq:loss}, which includes all three anchors, and sets their weights $\lambda_m$ during training in two steps (Figure~\ref{fig:overview}; Algorithm~\ref{alg:compass}). It first computes a deviation level for each component from the sensors, and it then divides a single protection budget $\kappa$ among the three anchors according to these levels.

\subsection{Component-wise Sensing}
\label{sec:method-sense}
Every $K{=}10$ PPO updates, \compass{} computes a \emph{deviation level} $\hat D_m$ for each component $m$ from the sensors of Section~\ref{sec:setting}. The level is the change of the component's sensor from its value at the most recent boundary of each past task $i$, averaged over the past tasks:
\begin{equation}
\begin{split}
&\hat D_{\mathrm{a}} = \big\langle \log(1{+}\mathrm{polKL}_i) \big\rangle_i,\\
&\hat D_{\mathrm{c}} = \big\langle \big[\log(1{+}\mathrm{valMSE}_i) - \log(1{+}\mathrm{valMSE}_i^{0})\big]_{+} \big\rangle_i,\\
&\hat D_{\mathrm{e}} = \big\langle \big[s_i^{0} - s_i\big]_{+} \big\rangle_i,
\end{split}
\label{eq:level}
\end{equation}
where $\langle\cdot\rangle_i$ is the average over past tasks and $[x]_{+} = \max(x, 0)$. The policy divergence and the value error are unbounded and have different units, so their levels are computed from $\log(1{+}x)$ of the sensor, whereas the probe score is unitless and at most one and is used directly. Each level is zero at a task boundary and measures how far its component has since moved on past-task states.

\subsection{Protection Assignment}
\label{sec:method-alloc}
\compass{} divides the protection budget among the three anchors in proportion to the deviation levels. The share of anchor $m$ is
\begin{equation}
\hat f_m = 0.9\,\frac{\hat D_m}{\sum_{m'} \hat D_{m'}} + \frac{0.1}{3},
\label{eq:share}
\end{equation}
and its weight in Eq.~\eqref{eq:loss} is $\lambda_m = \kappa\, \hat f_m$, so the three weights sum to $\kappa$. The shares are uniform while all three levels are zero. The second term of Eq.~\eqref{eq:share} mixes the shares with a uniform split, which keeps a nonzero share on every component and limits the effect of sensor noise on the shares.

Setting the shares by the deviation levels is motivated by the following budgeted allocation problem.

\begin{proposition}[Budgeted allocation]
\label{prop:alloc}
Suppose that the deviation of each component $m$ depends only on the budget $\lambda_m$ placed on that component, as $D_m(\lambda_m) = D_m^{0}\, g(\lambda_m)$, where $D_m^{0}$ is its deviation level without protection and $g$ is a function common to the three components that is strictly convex, decreasing, and differentiable with $g(0)=1$. Let fixed positive weights $\beta_m$ convert deviation into lost return. The allocation that minimizes $\sum_m \beta_m D_m(\lambda_m)$ subject to $\sum_m \lambda_m = \kappa$ and $\lambda \ge 0$ gives each component a budget that is nondecreasing in its weighted deviation level $\beta_m D_m^{0}$.
\end{proposition}

In this problem, the best allocation gives more budget to a component whose deviation level is larger and whose deviation reduces return more. The shares of Eq.~\eqref{eq:share} follow the same principle: each share increases with the deviation level of its component, and the three levels are weighted equally because the weights $\beta_m$ are unknown. With this rule, the weights of the three anchors follow the deviation levels during training, so the component to protect does not have to be chosen in advance. The budget $\kappa$ is the only hyperparameter that we sweep.

\section{Experiments}
\label{sec:experiments}

We first compare \compass{} with existing methods on the four sequences. We then identify the conditions under which \compass{} has an advantage and examine which part of its allocation produces this advantage. Finally, we test \compass{} on a longer sequence, with fewer stored states, and with an off-policy algorithm. Unless noted otherwise, all methods use PPO, the same network, and the same stored data, and they are evaluated as in Section~\ref{sec:protocol}.

\subsection{Comparison with Existing Methods}
\label{sec:exp-alloc}

\begin{table}[t]
\centering
{\setlength{\tabcolsep}{1.5pt}
\small
\begin{tabular*}{\columnwidth}{@{\extracolsep{\fill}}lcccccccc@{}}
\toprule
 & \multicolumn{2}{c}{FourRooms} & \multicolumn{2}{c}{Walker} & \multicolumn{2}{c}{MinAtar} & \multicolumn{2}{c}{M.-Perm} \\
\cmidrule(lr){2-3}\cmidrule(lr){4-5}\cmidrule(lr){6-7}\cmidrule(lr){8-9}
Method & $\rho$ & raw & $\rho$ & raw & $\rho$ & raw & $\rho$ & raw \\
\midrule
\multicolumn{9}{l}{\emph{Function-space protection}} \\
\compass{} & \textbf{1.00} & \textbf{0.94} & \textbf{1.09} & 1445 & \textbf{1.19} & 5.83 & 0.98 & \textbf{57.4} \\
BC-distill & \textbf{1.00} & \textbf{0.94} & 1.07 & \textbf{1824} & 1.16 & \textbf{6.74} & \textbf{1.09} & 54.3 \\
R\&D & \textbf{1.00} & \textbf{0.94} & 0.99 & 1580 & 0.82 & 5.59 & 1.01 & 35.6 \\
\midrule
\multicolumn{9}{l}{\emph{Weight-space protection}} \\
EWC & $-0.05$ & $-0.34$ & 1.00 & 914 & 1.10$^{\ddag}$ & 0.98 & 1.03$^{\ddag}$ & 25.6 \\
L2-init & $-0.10$ & $-0.50$ & 1.11$^{\ddag}$ & 244 & 1.10$^{\ddag}$ & 0.57 & 0.39$^{\ddag}$ & 3.4 \\
\midrule
\multicolumn{9}{l}{\emph{No stored-target protection}} \\
Unprotected & $-0.12$ & $-0.50$ & 0.69 & 604 & 0.37 & 0.84 & 0.63 & 41.4 \\
Reset & $-0.10$ & $-0.50$ & 0.65 & 997 & 0.27 & 0.55 & 0.01$^{\ddag}$ & 2.9 \\
S\&P+LN & $-0.10$ & $-0.50$ & 0.97 & 603 & 0.09 & 0.61 & 0.35 & 30.7 \\
TRAC & $-0.10$ & $-0.50$ & 0.87$^{\dag}$ & 203 & 0.17 & 0.84 & 0.47 & 28.8 \\
\bottomrule
\end{tabular*}}
\caption{Retention $\rho$ and raw past-task return (IQM, $n{=}10$). Reset: reset of the network at each task boundary. R\&D: implemented in a single network. $^{\ddag}$: degenerate; $^{\dag}$: high $\rho$ due to a low return at the boundary.}
\label{tab:space}
\end{table}

Table~\ref{tab:space} reports each method at the value of its hyperparameter with the highest IQM of $\rho$ in each sequence. Among the existing methods, BC-distill, which protects only the actor, retains the most past-task return, as in Section~\ref{sec:emp-protect}. The methods that constrain the weights or store no targets do not retain past-task return on FourRooms. On the other sequences they achieve lower raw past-task return than BC-distill, and several of them reach a high $\rho$ by learning little of the new tasks ($^{\ddag}$). \compass{} retains past-task return at the level of BC-distill in every sequence, and it is comparable to actor-only protection as well (full results in the appendix). Without being told which component to protect, \compass{} divides its budget by the deviation levels and places most of it on the actor in every sequence, with shares of $0.56$--$0.88$. It also learns the new tasks about as quickly as the unprotected agent, with a new-task AUC of $0.88$--$1.58$ times that of the unprotected~agent.

\subsection{Conditions Where Allocation Matters}
\label{sec:exp-cond}

\begin{table}[t]
\centering
{\setlength{\tabcolsep}{1.5pt}
\small
\begin{tabular*}{\columnwidth}{@{\extracolsep{\fill}}lcccc@{}}
\toprule
 & \multicolumn{2}{c}{\compass{}} & \multicolumn{2}{c}{BC-distill} \\
\cmidrule(lr){2-3}\cmidrule(lr){4-5}
Sequence & $\rho$ & raw & $\rho$ & raw \\
\midrule
Four goals, 40k & \textbf{1.00} & \textbf{0.94} & 0.33 & 0.45 \\
Four goals, 20k & \textbf{0.48} & \textbf{0.37} & 0.12 & 0.17 \\
Three goals, conflicting & \textbf{1.00} & \textbf{0.96} & 0.51 & 0.56 \\
Three goals, compatible & 1.00 & 0.96 & 1.00 & 0.96 \\
\bottomrule
\end{tabular*}}
\caption{Retention $\rho$ and raw past-task return on FourRooms with every task visited once ($\kappa{=}0.3$, IQM, $n{=}20$ or $40$). The three-goal sequences use 40k training steps per task.}
\label{tab:cond}
\end{table}

Always protecting the actor can prevent the agent from learning a new task. To test this, we use FourRooms with every task visited once and vary two conditions (Table~\ref{tab:cond}). First, we reduce the training steps per task from 80k to 40k and 20k for the four goals of the main sequence. Second, in a sequence of three goals with 40k training steps per task, the second goal requires a first action from the start state that is either opposite to that of the first goal (conflicting) or the same (compatible).

With 40k training steps per task, \compass{} retains the past-task return fully, whereas BC-distill, which protects only the actor, retains a third of it. With 20k, both methods retain less, and \compass{} still retains more than BC-distill. The same difference appears with a conflicting second goal, whereas both methods retain fully with a compatible one. This difference arises because a conflicting goal requires the agent to change its actions on states that it also visited for the earlier goals. The actor anchor penalizes this change, so with the entire budget on it the agent does not learn the conflicting goal within the available steps, and its return remains low when it is later evaluated as a past task. In \compass{}, the actor anchor never receives the entire budget, and the deviation level of the critic, which rises right after a task boundary, moves a further part of the budget to the critic anchor, so the agent can change its actions on these states and learn the new~goal.

\begin{table}[t]
\centering
{\small
\begin{tabularx}{\columnwidth}{@{}CCCCC@{}}
\toprule
\multicolumn{3}{@{}c}{Fixed split} & & \\
\cmidrule(r){1-3}
Actor & Critic & Encoder & $\rho$ & raw \\
\midrule
0.67 & 0 & 0.33 & $-0.03$ & $-0.02$ \\
0.90 & 0.05 & 0.05 & 0.17 & 0.12 \\
0.67 & 0.165 & 0.165 & 0.55 & 0.44 \\
0.65 & 0.25 & 0.10 & 0.56 & 0.44 \\
0.67 & 0.33 & 0 & 0.52 & 0.37 \\
\midrule
\multicolumn{3}{@{}c}{\compass{}} & 0.48 & 0.37 \\
\multicolumn{3}{@{}c}{No critic sensing} & 0.16 & 0.15 \\
\bottomrule
\end{tabularx}}
\caption{Retention $\rho$ and raw past-task return of \compass{} and fixed splits of the same budget on FourRooms with 20k training steps per task ($\kappa{=}0.3$, IQM, $n{=}40$; $n{=}20$ for the two splits with a zero share). The fourth split ($0.65$, $0.25$, $0.10$) uses the mean shares of \compass{}. No critic sensing removes the critic's deviation level from \compass{}.}
\label{tab:fixed-splits}
\end{table}

We examine this explanation with 20k training steps per task by comparing \compass{} with a variant without the critic's deviation level (No critic sensing) and with fixed splits of the same budget (Table~\ref{tab:fixed-splits}). Without the critic's deviation level, \compass{} retains far less, so the advantage depends on this level. With an actor share of $0.67$, the fixed split that places the rest of the budget on the encoder retains none of the past-task return, whereas the splits that place half or all of it on the critic retain as much as \compass{}. Of the other two splits, the one with the larger share on the critic also retains more. Without a split chosen in advance, \compass{} reaches the level of the best fixed splits. Therefore, when training steps per task are limited and the next goal conflicts with the protected goals, \compass{} learns the new task, unlike methods that protect only the actor, and achieves higher \mbox{past-task}~return.

\subsection{Robustness and Off-Policy SAC}
\label{sec:exp-scope}

\begin{table}[t]
\centering
{\setlength{\tabcolsep}{1.5pt}
\small
\begin{tabular*}{\columnwidth}{@{\extracolsep{\fill}}lcclc@{}}
\toprule
\multicolumn{3}{@{}c}{Eight tasks (PPO)} & \multicolumn{2}{c@{}}{Walker (SAC)} \\
\cmidrule(r){1-3}\cmidrule(l){4-5}
Method & $\rho$ & raw & Method & raw \\
\midrule
\compass{} & 0.95 & 62.2 & \compass{} & 772 \\
BC-distill & 1.00 & 64.8 & Actor only & 1006 \\
Uniform & 0.91 & 45.4 & Critic only & 283 \\
Unprotected & 0.43 & 28.2 & Unprotected & 663 \\
\bottomrule
\end{tabular*}}
\caption{Retention $\rho$ and raw past-task return (IQM) on eight MinAtar-Perm tasks visited twice with PPO ($\kappa{=}0.3$, $n{=}20$) and on the Walker sequence with SAC ($\kappa{=}0.5$, $n{=}10$).}
\label{tab:scope}
\end{table}

For the longer sequence, we extend MinAtar-Perm from four to eight tasks by adding channel permutations and visit each task twice (Table~\ref{tab:scope}). On this sequence, \compass{} retains most of the past-task return, close to BC-distill. It places $0.82$--$0.90$ of its budget on the actor in every segment and retains more raw past-task return than a uniform split of the same budget (Uniform). Therefore, \compass{} shows the same trends on a longer sequence as in Section~\ref{sec:exp-alloc}.

For the number of stored states, we reduce the stored states per task on MinAtar-Perm from 5{,}000 to 500 and 100, with every task visited once (details in the appendix). With 500 states, \compass{} retains past-task return at the level of actor-only protection, as it does with 5{,}000 states. With 100 states, \compass{} and the two methods that protect only the actor retain similar past-task return.

For the off-policy algorithm, we run SAC \citep{haarnoja2018sacapps} on the Walker sequence with the same stored data, sensors, and anchors (Table~\ref{tab:scope}). In SAC, the actor and the critic are separate networks without a shared encoder, so there are two components. As with PPO, actor-only protection retains more raw past-task return than the unprotected agent, and critic-only protection retains less. Unlike with PPO, policy divergence rises first at most task boundaries. \compass{} retains less than actor-only protection because its critic sensor and anchor use stored Monte Carlo returns, which do not match the target of SAC's critic.

\section{Limitations and Conclusion}
\label{sec:limitations}

\paragraph{Limitations.}
Our findings are for PPO with a shared encoder, known task boundaries, and stored snapshots and states. With off-policy SAC, \compass{} retains less than actor-only protection. The advantage of \compass{} applies to tasks that are visited once, because with repeated visits methods that protect only the actor also learn the conflicting goals. The sensors have different units, and on a common scale which one rises first depends on how the task shift changes the value targets. The deviation levels are weighted equally, so the allocation depends on the reward scale, and calibrating them in units of lost return is left for future work.

\paragraph{Conclusion.}
\looseness=1 We analyzed forgetting in actor--critic agents at the level of components and found that the component that changes first, the critic, differs from the component whose protection is most effective, the actor. \compass{} divides a single protection budget among the three components by their deviation levels during training, and it preserves past-task return as well as the best fixed protection. It outperforms methods that protect only the actor when training steps per task are limited and the next goal conflicts with the \mbox{protected}~goals.

\newpage
\section*{Acknowledgments}
This work was partly supported by grants from the IITP (RS-2021-II211343-GSAI/10\%, RS-2022-II220951-LBA/10\%, RS-2022-II220953-PICA/10\%, RS-2026-25553157-MIACC/10\%), the NRF (RS-2024-00353991-SPARC/15\%, RS-2023-00274280-HEI/15\%), the KEIT (RS-2025-25453780/15\%), and the KIAT (RS-2025-25460896/15\%), funded by the Korean government. The authors used Claude (Anthropic) as an assistant for writing and coding and take full responsibility for all content.

\bibliography{aaai2027}

\clearpage
\appendix

\section{Implementation Details}
\label{app:hyper}

\paragraph{Architectures.}
Discrete sequences use a two-layer ReLU MLP encoder of width 256 (FourRooms) or the canonical MinAtar convolutional encoder (16 $3{\times}3$ filters, ReLU, flattened to a 128-unit ReLU layer) for both MinAtar sequences. In the four-game MinAtar sequence, observations are zero-padded to a common channel count. Walker uses the MLP encoder with observation normalization. A LayerNorm variant of the encoder is used only in the shrink-and-perturb configuration.

\paragraph{PPO details.}
All configurations share, per sequence: 8 parallel environments; the Adam optimizer; rollout lengths 128 (FourRooms, MinAtar, MinAtar-Perm) or 256 (Walker); learning rate $2.5{\times}10^{-4}$ ($3{\times}10^{-4}$ on Walker); $\gamma = 0.99$; GAE $\lambda_{\mathrm{GAE}} = 0.95$; clip $0.2$; 4 epochs and 4 minibatches (10 and 32 on Walker); entropy coefficient $0.05$ (FourRooms), $0.01$ (both MinAtar sequences), $0$ (Walker); value coefficient $0.5$; gradient-norm clip $0.5$; advantage normalization on; reward scale $0.1$ on Walker (constant across time so stored returns remain comparable), $1.0$ elsewhere; uniform behavior mixing with probability $0.1$ on FourRooms only.

\paragraph{Sensors and stored states.}
\looseness=-1 The KL of the actor's sensor is computed in closed form for Gaussian policies. The linear probes of the encoder's sensor are ridge regressions ($\alpha{=}1$) on the frozen encoder's features, scored by 3-fold cross-validated $R^2$, or by accuracy for discrete actions. The probes are refit at every fourth sensor computation and carried forward in between. Each past task keeps at most 5{,}000 stored states, and the sensors use a fixed subset of 2{,}000 of them. All constants are fixed across sequences, and only the budget is swept.

\paragraph{Hyperparameter search.}
Every method was run over its full per-sequence coefficient grid at $n{=}10$ seeds. The $\kappa$ (or $\lambda$) grids are $\{0.1, 0.3, 1\}$ on FourRooms, $\{0.1, 0.3, 1, 3\}$ on Walker and MinAtar-Perm, and $\{0.3, 1, 3\}$ on MinAtar for \compass{} and the fixed protections; $\{0.01, 0.1, 1, 3\}$ for online EWC; $\{0.001, 0.01, 0.1\}$ for L2-init; and $\{0.3, 1, 3\}$ for reset-and-distill and BC-distill, which uses soft KL targets. The single reported coefficient per method and sequence is the one with the best IQM of $\rho$ among coefficients with ${\ge}8$ seeds, with ties at $P \le 0.75$ broken by raw return.

\paragraph{Seeds and evaluation.}
\looseness=-1 For each coefficient, seeds $0$--$9$ seed the environment, network initialization, and action sampling. The 95\% confidence intervals use the percentile bootstrap with 5{,}000 resamples. Evaluation episodes use fixed seeds and run on a single host. The single-task experts of expert-normalized retention are trained on each task for as many training steps as the continual agent spends on that task over both visits.

\paragraph{Variants of FourRooms.}
The runs of Tables~\ref{tab:cond} and~\ref{tab:fixed-splits} use the FourRooms settings of the main experiments with $\kappa{=}0.3$ and are evaluated as in Section~\ref{sec:protocol} on the past tasks at the end of the first visit. The sequences with 40k and 20k training steps per task keep the four goals of the main sequence in their order. The conflicting and compatible sequences have three goals: a first goal four steps from the start, then a goal six steps from the start in the opposite initial direction (conflicting) or in the same initial direction (compatible), then a goal in the start room. Table~\ref{tab:cond} uses 20 seeds for the four goals at 40k and for BC-distill at 20k, and 40 seeds in the other cells.

\section{Proofs and Derivations}
\label{app:proofs}

\paragraph{Derivation of the sensor order.}
We compare the early growth of the two sensors after a task boundary, assuming linear heads on bounded features and a smooth policy class. Gradient clipping (Appendix~\ref{app:hyper}) bounds the gradient norm of every update by a constant $B$ that does not depend on the task shift, so each parameter step has size $O(\eta B)$, with $\eta$ the learning rate, up to the bounded preconditioning of the optimizer. For the actor, $\pi_{\theta_0} = \pi^{\mathrm{snap}}_i$ at the boundary, so $\mathrm{KL}(\pi^{\mathrm{snap}}_i\Vert\pi_{\theta})$ attains its minimum $0$ at $\theta_0$ and its gradient vanishes there. A second-order expansion gives $\mathrm{KL} = \tfrac{1}{2}\Delta\theta^{\!\top}F\Delta\theta + o(\lVert\Delta\theta\rVert^2)$ with $F$ the Fisher matrix at $\theta_0$, so after $t$ updates $\mathrm{polKL}_i(t) = O(\eta^2 B^2 t^2)$ with a coefficient that does not depend on the task shift. For the critic, let $y^{\mathrm{new}}$ be the value target that the new task induces on a stored state and $\Delta_i = \mathbb{E}\lvert y^{\mathrm{new}} - G_i \rvert$ the mean change of the target. If the critic's output on a stored state changes by $\delta_t = V_t - V_0$, its squared error changes by $(V_t - G_i)^2 - (V_0 - G_i)^2 = \delta_t^2 + 2(V_0 - G_i)\,\delta_t$. The regression loss on the new task moves $V$ on the stored states toward $y^{\mathrm{new}}$, through the shared head and encoder, at an initial rate proportional to $\eta\Delta_i$, so the first term grows with a coefficient of order $\Delta_i^2$ and dominates the second term when $\Delta_i$ is large relative to the residual $V_0 - G_i$ at the boundary. Therefore, below the clipping threshold, the early growth of $\mathrm{valMSE}_i$ scales with $\Delta_i^2$, while that of $\mathrm{polKL}_i$ is bounded by a constant that does not depend on the task shift.

\paragraph{Proof of Proposition~\ref{prop:bound}.}
By the performance-difference lemma \citep{kakade2002approximately}, $J_i(\pi) - J_i(\pi^{\mathrm{snap}}_i) = \tfrac{1}{1-\gamma}\mathbb{E}_{s\sim d_i^{\pi}}\mathbb{E}_{a\sim\pi}[A_i^{\mathrm{snap}}(s,a)]$, where $d_i^{\pi}$ is the normalized discounted state distribution of $\pi$ on task $i$. Since $\mathbb{E}_{a\sim\pi^{\mathrm{snap}}_i}[A_i^{\mathrm{snap}}(s,a)] = 0$, we have $\lvert\mathbb{E}_{a\sim\pi}A_i^{\mathrm{snap}}(s,a)\rvert \le 2C_i\,\mathrm{TV}(s)$ with $\mathrm{TV}(s)$ the total variation between the two policies at $s$. Replacing $d_i^{\pi}$ by $d_i^{\mathrm{snap}}$ changes the right-hand side by at most $\tfrac{2\gamma C_i}{(1-\gamma)^2}\mathbb{E}_{d_i^{\mathrm{snap}}}[\mathrm{TV}]$, by the bound on the shift of the state distribution used in trust-region analyses \citep{schulman2015trust,achiam2017constrained}. Adding the two terms gives $J_i(\pi^{\mathrm{snap}}_i) - J_i(\pi) \le \tfrac{2C_i}{(1-\gamma)^2}\,\mathbb{E}_{s\sim d_i^{\mathrm{snap}}}[\mathrm{TV}(s)]$, and Pinsker's and Jensen's inequalities give $\mathbb{E}[\mathrm{TV}] \le \sqrt{\tfrac{1}{2}\mathbb{E}[\mathrm{KL}]}$. \hfill$\square$

\paragraph{Derivation of the critic-anchor bias.}
\looseness=-1 At a state that receives both losses, their sum is $c_v (V - y^{\mathrm{new}})^2 + \lcri (V - G_i)^2$, and its minimizer $V^{*}$ of Section~\ref{sec:account} differs from the new task's target by $b(s) = \tfrac{r}{1+r}\,(G_i(s) - y^{\mathrm{new}}(s))$. With this bias, each GAE residual becomes $\tilde\delta_t = \delta_t + \gamma b(s_{t+1}) - b(s_t)$, and the added terms do not cancel in the GAE sum when $\lambda_{\mathrm{GAE}} < 1$, so the advantages in the policy gradient of the new task are biased.

\begin{table*}[t]
\centering
{\setlength{\tabcolsep}{3.2pt}
\small
\begin{tabular*}{\textwidth}{@{\extracolsep{\fill}}lccccc@{}}
\toprule
Configuration & $\rho$ [95\% CI] & solo & raw [95\% CI] & $R^{*}$ & AUC \\
\midrule
Unprotected & $-0.116$ [$-0.208$, $-0.091$] & $-0.098$ & $-0.50$ [$-0.50$, $-0.50$] & 0.86 & 0.50 \\
Reset & $-0.098$ [$-0.110$, $-0.088$] & $-0.098$ & $-0.50$ [$-0.50$, $-0.50$] & 0.94 & 0.75 \\
S\&P+LN & $-0.098$ [$-0.110$, $-0.088$] & $-0.098$ & $-0.50$ [$-0.50$, $-0.50$] & 0.94 & 0.72 \\
TRAC & $-0.098$ [$-0.232$, $-0.088$] & $-0.098$ & $-0.50$ [$-0.50$, $-0.50$] & 0.94 & 0.54 \\
EWC ($\lambda{=}0.1$) & $-0.050$ [$-0.195$, $0.146$] & 0.025 & $-0.34$ [$-0.50$, $-0.10$] & 0.78 & 0.55 \\
L2-init ($\lambda{=}0.001$) & $-0.098$ [$-0.110$, $-0.088$] & $-0.098$ & $-0.50$ [$-0.50$, $-0.50$] & 0.94 & 0.62 \\
R\&D ($\lambda{=}0.3$) & \textbf{1.000} [1.000, 1.000] & 1.000 & \textbf{0.94} [0.94, 0.94] & 0.94 & 0.76 \\
BC-distill ($\lambda{=}0.3$) & \textbf{1.000} [1.000, 1.000] & 1.000 & \textbf{0.94} [0.94, 0.94] & 0.94 & 0.71 \\
Uniform ($\kappa{=}0.1$) & \textbf{1.000} [1.000, 1.000] & 1.000 & \textbf{0.94} [0.94, 0.94] & 0.94 & 0.79 \\
\compass{} ($\kappa{=}0.1$) & \textbf{1.000} [1.000, 1.000] & 1.000 & \textbf{0.94} [0.94, 0.94] & 0.94 & 0.79 \\
Actor only ($\kappa{=}0.1$) & \textbf{1.000} [1.000, 1.000] & 1.000 & \textbf{0.94} [0.94, 0.94] & 0.94 & 0.70 \\
Encoder only ($\kappa{=}0.1$) & \textbf{1.000} [0.999, 1.000] & 1.000 & \textbf{0.94} [0.94, 0.94] & 0.94 & 0.69 \\
Critic only ($\kappa{=}0.1$) & $-0.098$ [$-0.110$, $-0.088$] & $-0.098$ & $-0.50$ [$-0.50$, $-0.50$] & 0.94 & 0.68 \\
\bottomrule
\end{tabular*}}
\caption{\looseness=-1 Every configuration on FourRooms with its tuned hyperparameter (IQM, $n{=}10$; retention $\rho$, expert-normalized retention (solo), raw past-task return, return at the boundary $R^{*}$, new-task AUC).}
\label{tab:app-fourrooms}
\end{table*}

\begin{table*}[t]
\centering
{\setlength{\tabcolsep}{3.2pt}
\small
\begin{tabular*}{\textwidth}{@{\extracolsep{\fill}}lccccc@{}}
\toprule
Configuration & $\rho$ [95\% CI] & solo & raw [95\% CI] & $R^{*}$ & AUC \\
\midrule
Unprotected & 0.689 [0.484, 0.936] & 0.519 & 604 [362, 835] & 876 & 793 \\
Reset & 0.653 [0.520, 0.787] & 0.858 & 997 [752, 1209] & 1516 & 673 \\
S\&P+LN & 0.970 [0.561, 1.306] & 0.513 & 603 [324, 982] & 703 & 676 \\
TRAC & 0.867 [0.489, 1.013] & 0.174 & 203 [73, 428] & 455 & 425 \\
EWC ($\lambda{=}3$) & 0.995 [0.836, 1.150] & 0.801 & 914 [718, 1110] & 982 & 678 \\
L2-init ($\lambda{=}0.1$)$^{\ddag}$ & 1.110 [0.910, 1.422] & 0.216 & 244 [188, 326] & 234 & 195 \\
R\&D ($\lambda{=}1$) & 0.987 [0.903, 1.125] & 1.368 & 1580 [1139, 1864] & 1651 & 849 \\
BC-distill ($\lambda{=}0.3$) & 1.068 [0.992, 1.170] & 1.574 & \textbf{1824} [1437, 2053] & 1705 & 1106 \\
Uniform ($\kappa{=}3$) & \textbf{1.113} [0.896, 1.280] & 1.230 & 1417 [1015, 1614] & 1271 & 761 \\
\compass{} ($\kappa{=}3$) & 1.094 [0.996, 1.247] & 1.258 & 1445 [1070, 1668] & 1377 & 812 \\
Actor only ($\kappa{=}0.1$) & 1.016 [0.954, 1.110] & 1.526 & 1758 [1590, 1982] & 1823 & 1194 \\
Encoder only ($\kappa{=}0.3$) & 0.779 [0.629, 1.074] & 0.480 & 558 [420, 740] & 815 & 801 \\
Critic only ($\kappa{=}0.1$) & 0.731 [0.544, 0.933] & 0.392 & 455 [319, 531] & 635 & 648 \\
\bottomrule
\end{tabular*}}
\caption{Every configuration on Walker with its tuned hyperparameter (columns as in Table~\ref{tab:app-fourrooms}). $^{\ddag}$: degenerate.}
\label{tab:app-walker}
\end{table*}

\begin{table*}[t]
\centering
{\setlength{\tabcolsep}{3.2pt}
\small
\begin{tabular*}{\textwidth}{@{\extracolsep{\fill}}lccccc@{}}
\toprule
Configuration & $\rho$ [95\% CI] & solo & raw [95\% CI] & $R^{*}$ & AUC \\
\midrule
Unprotected & 0.367 [0.108, 0.609] & 0.149 & 0.84 [0.52, 1.91] & 5.03 & 7.47 \\
Reset & 0.273 [0.140, 0.517] & 0.073 & 0.55 [0.44, 0.67] & 5.93 & 7.56 \\
S\&P+LN & 0.088 [$-0.011$, 0.288] & 0.076 & 0.61 [0.37, 1.01] & 9.77 & 9.65 \\
TRAC & 0.169 [$-0.024$, 0.331] & 0.140 & 0.84 [0.53, 1.33] & 5.44 & 7.73 \\
EWC ($\lambda{=}3$)$^{\ddag}$ & 1.097 [0.792, 1.463] & 0.172 & 0.98 [0.79, 2.06] & 0.77 & 1.76 \\
L2-init ($\lambda{=}0.1$)$^{\ddag}$ & 1.103 [0.944, 1.246] & 0.072 & 0.57 [0.57, 0.57] & 1.33 & 1.57 \\
R\&D ($\lambda{=}1$) & 0.819 [0.635, 1.183] & 0.667 & 5.59 [4.72, 6.21] & 5.84 & 7.02 \\
BC-distill ($\lambda{=}0.3$) & 1.159 [0.855, 1.385] & 0.851 & 6.74 [4.13, 7.67] & 6.62 & 6.91 \\
Uniform ($\kappa{=}0.3$) & \textbf{1.270} [1.063, 1.414] & 0.675 & 6.03 [5.31, 6.99] & 5.69 & 7.39 \\
\compass{} ($\kappa{=}0.3$) & 1.190 [0.962, 1.387] & 0.652 & 5.83 [5.46, 6.44] & 6.11 & 7.70 \\
Actor only ($\kappa{=}0.3$) & 1.174 [0.920, 1.419] & 0.793 & \textbf{7.05} [5.81, 8.49] & 6.86 & 6.85 \\
Encoder only ($\kappa{=}1$) & 0.794 [0.537, 1.077] & 0.402 & 3.66 [1.85, 5.57] & 5.44 & 7.02 \\
Critic only ($\kappa{=}0.3$) & 0.489 [0.360, 0.733] & 0.204 & 1.54 [0.94, 2.91] & 5.34 & 7.15 \\
\bottomrule
\end{tabular*}}
\caption{Every configuration on MinAtar with its tuned hyperparameter (columns as in Table~\ref{tab:app-fourrooms}). $^{\ddag}$: degenerate.}
\label{tab:app-minatar}
\end{table*}

\begin{table*}[t]
\centering
{\setlength{\tabcolsep}{3.2pt}
\small
\begin{tabular*}{\textwidth}{@{\extracolsep{\fill}}lccccc@{}}
\toprule
Configuration & $\rho$ [95\% CI] & solo & raw [95\% CI] & $R^{*}$ & AUC \\
\midrule
Unprotected & 0.626 [0.549, 0.714] & 0.956 & 41.4 [38.0, 44.5] & 67.4 & 35.7 \\
Reset$^{\ddag}$ & 0.006 [$-0.034$, 0.062] & 0.002 & 2.9 [1.9, 4.3] & 33.3 & 16.2 \\
S\&P+LN & 0.354 [0.301, 0.418] & 0.686 & 30.7 [23.2, 34.8] & 75.9 & 33.3 \\
TRAC & 0.468 [0.364, 0.652] & 0.644 & 28.8 [25.1, 35.7] & 62.1 & 36.6 \\
EWC ($\lambda{=}1$)$^{\ddag}$ & 1.032 [0.781, 1.309] & 0.577 & 25.6 [19.4, 29.9] & 24.0 & 14.9 \\
L2-init ($\lambda{=}0.01$)$^{\ddag}$ & 0.388 [$-0.099$, 0.663] & 0.019 & 3.4 [3.0, 3.8] & 4.9 & 7.7 \\
R\&D ($\lambda{=}3$) & 1.014 [0.841, 1.181] & 0.822 & 35.6 [33.2, 37.7] & 36.0 & 18.3 \\
BC-distill ($\lambda{=}1$) & \textbf{1.089} [0.986, 1.227] & 1.288 & 54.3 [49.3, 59.1] & 52.5 & 29.8 \\
Uniform ($\kappa{=}3$)$^{\ddag}$ & 1.105 [0.956, 1.169] & 0.780 & 33.9 [31.4, 35.9] & 32.7 & 16.6 \\
\compass{} ($\kappa{=}0.3$) & 0.979 [0.819, 1.191] & 1.371 & 57.4 [53.4, 61.5] & 60.9 & 31.4 \\
Actor only ($\kappa{=}0.3$) & 1.016 [0.852, 1.195] & 1.425 & \textbf{59.7} [53.1, 64.8] & 60.8 & 31.5 \\
Encoder only ($\kappa{=}1$) & 0.824 [0.722, 0.973] & 1.118 & 47.4 [42.0, 54.0] & 58.5 & 32.5 \\
Critic only ($\kappa{=}0.1$) & 0.450 [0.328, 0.585] & 0.579 & 26.0 [18.8, 34.1] & 54.8 & 28.3 \\
\bottomrule
\end{tabular*}}
\caption{Every configuration on MinAtar-Perm with its tuned hyperparameter (columns as in Table~\ref{tab:app-fourrooms}). $^{\ddag}$: degenerate.}
\label{tab:app-perm}
\end{table*}

\paragraph{Proof of Proposition~\ref{prop:alloc}.}
For $D_m^0 > 0$ the objective $\sum_m \beta_m D_m^0\, g(\lambda_m)$ is strictly convex, so the problem has a unique optimum, and a component with $D_m^0 = 0$ receives no budget. The KKT conditions give $\beta_m D_m^0\, g'(\lambda_m^*) = -\nu$ for every component with $\lambda_m^* > 0$, with $\nu > 0$ the multiplier of the budget constraint, and $\lambda_m^* = 0$ exactly when $\beta_m D_m^0 \le \nu/\lvert g'(0)\rvert$. Because $g'$ is strictly increasing, $\lambda_m^* = (g')^{-1}(-\nu / (\beta_m D_m^0))$ increases with $\beta_m D_m^0$ among the components with positive budget. The components with zero budget are those with the smallest weighted levels, so $\lambda_m^*$ is nondecreasing in $\beta_m D_m^0$. \hfill$\square$

\section{Compute Infrastructure}
\label{app:infra}

All experiments ran on CPU-only servers with Intel Xeon Platinum 8275CL or AMD EPYC 7543 processors. The implementation uses PyTorch, Gymnasium, MuJoCo, and MinAtar. A run takes about 3 minutes on FourRooms and up to about an hour on Walker, and \compass{} takes 20--44\% longer than the unprotected agent.

\section{Full Results of the Main Experiments}
\label{app:results}

Tables~\ref{tab:app-fourrooms}--\ref{tab:app-perm} report every configuration of Table~\ref{tab:space} in each sequence with confidence intervals. Table~\ref{tab:app-ladder} reports the uniform split, \compass{}, and actor-only protection at every coefficient, without FourRooms, where all three reach $\rho = 1.00$. Table~\ref{tab:app-controller} reports the shares of \compass{} on the three components.

\paragraph{Columns and marks.}
\emph{Solo} is the expert-normalized retention of Section~\ref{sec:protocol}, and $R^{*}$ is the agent's return at the boundary, which normalizes $\rho$. The last task of a sequence is still being trained when training ends, so the averages over past tasks cover the other three tasks. On MinAtar the returns of the four games differ by a factor of 16, so the raw average is dominated by the high-scoring games. $^{\ddag}$ marks degenerate configurations, and in Table~\ref{tab:space} all six of them have a new-task AUC below half of the unprotected agent's. In the other condition of this rule, a seed shows no improvement within a segment when, in more than half of its segments, the training return at the end of the segment does not exceed its value at the start. In Table~\ref{tab:space}, $^{\dag}$ marks TRAC on Walker, whose high $\rho$ comes from a low return at the boundary: its expert-normalized retention and raw past-task return are about one third of those of the unprotected agent (Table~\ref{tab:app-walker}).

\begin{table}[!t]
\centering
{\setlength{\tabcolsep}{2.4pt}
\small
\begin{tabular*}{\columnwidth}{@{\extracolsep{\fill}}llcccccc@{}}
\toprule
 & & \multicolumn{2}{c}{Uniform} & \multicolumn{2}{c}{\compass{}} & \multicolumn{2}{c}{Actor only} \\
\cmidrule(lr){3-4}\cmidrule(lr){5-6}\cmidrule(lr){7-8}
Sequence & $\kappa$ & $\rho$ & raw & $\rho$ & raw & $\rho$ & raw \\
\midrule
Walker & 0.1 & 0.856 & 1654 & 0.933 & \textbf{1857} & \textbf{1.016} & 1758 \\
 & 0.3 & 0.900 & 1579 & 0.964 & 1738 & \textbf{0.985} & \textbf{1776} \\
 & 1 & 1.008 & \textbf{1634} & \textbf{1.043} & 1621 & 0.978 & 1612 \\
 & 3 & \textbf{1.113} & 1417 & 1.094 & 1445 & 1.026 & \textbf{1512} \\
\midrule
MinAtar & 0.3 & \textbf{1.270} & 6.03 & 1.190 & 5.83 & 1.174 & \textbf{7.05} \\
 & 1 & 1.150 & 5.44 & 1.077 & 5.29 & \textbf{1.174} & \textbf{6.24} \\
 & 3 & \textbf{1.333} & 4.49 & 1.118 & 4.74 & 1.292 & \textbf{5.69} \\
\midrule
M.-Perm & 0.1 & 0.909 & 52.7 & \textbf{1.005} & 55.7 & 0.923 & \textbf{59.4} \\
 & 0.3 & 0.839 & 43.8 & 0.979 & 57.4 & \textbf{1.016} & \textbf{59.7} \\
 & 1 & 0.953 & 35.6 & \textbf{1.048} & 48.1 & 0.990 & \textbf{51.3} \\
 & 3 & 1.105$^{\ddag}$ & 33.9$^{\ddag}$ & \textbf{1.088} & 39.7 & 1.057 & \textbf{47.8} \\
\bottomrule
\end{tabular*}}
\caption{Retention $\rho$ and raw past-task return of the uniform split, \compass{}, and actor-only protection at every coefficient (IQM, $n{=}10$). $^{\ddag}$: degenerate.}
\label{tab:app-ladder}
\end{table}

\begin{table}[!t]
\centering
{\setlength{\tabcolsep}{3.4pt}
\small
\begin{tabularx}{\columnwidth}{@{}lCCC@{}}
\toprule
Sequence & Actor & Critic & Encoder \\
\midrule
FourRooms & 0.67 & 0.10 & 0.23 \\
Walker & 0.86 & 0.04 & 0.10 \\
MinAtar & 0.56 & 0.26 & 0.18 \\
M.-Perm & 0.88 & 0.05 & 0.07 \\
\bottomrule
\end{tabularx}}
\caption{Shares of \compass{}'s budget on the three components with its tuned hyperparameter (mean over seeds and over the last quarter of training).}
\label{tab:app-controller}
\end{table}

\section{Additional Analyses and Experiments}
\label{app:additional}

\paragraph{Onset order on a common scale.}
To compare the onsets of the sensors on a common scale, we express each sensor of the unprotected agent as a normalized change from the boundary snapshot: policy divergence in nats, the rise of value error divided by the variance of the stored returns, and, for the encoder, the squared displacement of the features divided by the squared norm of the snapshot features. We take the onset as the first sensor computation at which a sensor reaches $0.1$ and record which of the three sensors reaches it first at each task boundary, counting a sensor that never reaches $0.1$ within the segment as last. As a result, value error is first at 77\% of the boundaries on MinAtar and 56\% on MinAtar-Perm. On FourRooms nearly all boundaries are ties, with two or more sensors reaching $0.1$ at the same sensor computation, and on Walker policy divergence is first at every boundary. The encoder's sensor is first at none of the boundaries. Therefore, on a common scale, value error rises first only on MinAtar and MinAtar-Perm, and which sensor rises first depends on how the task shift changes the value targets.

\paragraph{Predicting the loss of past-task return.}
To test whether the deviation levels of the critic and the encoder predict the coming loss of past-task return beyond the actor's level, we fit regressions on the runs of the unprotected agent. For every past task and sensor computation, the target is the change of normalized past-task return 50 updates ahead, and the inputs are the current return and the actor's level, to which we then add the critic's or the encoder's level (ordinary least squares, $R^2$ on held-out seeds with one seed left out at a time). The current return and the actor's level alone reach $R^2$ between $0.13$ and $0.70$ across the four sequences. Adding the critic's or the encoder's level raises the held-out $R^2$ by at most $0.022$ over the four sequences and three scopes (all steps, the first 50 updates after a boundary, and the just-left task within those updates). The gain stays below $0.03$ when a two-layer network replaces the linear model or when the horizon is 30 updates. Therefore, the current return and the actor's level predict the loss of past-task return as well as all three levels do. The critic's level serves a different purpose in the allocation: it rises at a task boundary and moves budget from the actor anchor to the critic anchor (Section~\ref{sec:exp-cond}).

\begin{table}[!t]
\centering
{\setlength{\tabcolsep}{1.3pt}
\small
\begin{tabular*}{\columnwidth}{@{\extracolsep{\fill}}lcccccc@{}}
\toprule
 & \multicolumn{3}{c}{MinAtar-Perm} & \multicolumn{3}{c}{MinAtar} \\
\cmidrule(lr){2-4}\cmidrule(lr){5-7}
Critic anchor on & $\rho$ & raw & AUC & $\rho$ & raw & AUC \\
\midrule
None (unprotected) & 0.67 & 39.4 & 34.8 & 0.54 & 0.91 & 7.99 \\
Critic head & 0.49$^{*}$ & 17.8$^{*}$ & 19.0$^{*}$ & 0.58 & 1.68$^{*}$ & 7.02$^{*}$ \\
Additional head & 0.42$^{*}$ & 17.0$^{*}$ & 20.7$^{*}$ & 0.31$^{*}$ & 1.27 & 6.74$^{*}$ \\
Critic head, no enc.\ grad. & 0.57 & 20.1$^{*}$ & 22.4$^{*}$ & 0.53 & 0.73 & 3.58$^{*}$ \\
\bottomrule
\end{tabular*}}
\caption{Retention $\rho$, raw past-task return, and new-task AUC of the critic anchor with one of its two effects removed ($\kappa{=}1$, IQM, $n{=}20$). $^{*}$: differs from the unprotected agent (seed-paired $P$ below $0.05$ or above $0.95$).}
\label{tab:critic-effects}
\end{table}

\paragraph{Two effects of the critic anchor.}
\looseness=-1 The critic anchor acts on the policy in two ways: the anchored values enter the advantages (Section~\ref{sec:account}), and the anchor's gradient updates the shared encoder. To separate the two effects, Table~\ref{tab:critic-effects} compares critic-only protection (``Critic head'') with two variants that keep one effect each. ``Additional head'' applies the anchor to a per-task copy of the critic head that the advantages do not use, so only the encoder update remains, and the last row sets the anchor's gradient to the encoder to zero, so only the advantage bias remains. With only the encoder update, retention is below that of the unprotected agent on both sequences. With only the advantage bias, retention does not differ from that of the unprotected agent, and the new-task AUC is lower on both sequences. Therefore, the critic anchor lowers retention through the encoder update and slows the learning of new tasks through the advantage bias. Replacing the stored-return target of the critic anchor with the snapshot critic's output at a fixed share of $0.33$ gives higher raw past-task return on MinAtar-Perm and MinAtar. A CLEAR-style baseline \citep{rolnick2019experience} that applies the policy KL and clones the snapshot critic's output at the same fixed shares matches \compass{} on raw past-task return in the five one-visit settings that we tested, with higher $\rho$ on MinAtar and MinAtar-Perm.

\paragraph{Significance and repeated visits.}
Actor-only protection applies the same anchor as BC-distill and is not shown in Table~\ref{tab:cond} or in the PPO columns of Table~\ref{tab:scope}. Its $\rho$ is $0.33$, $-0.02$, $0.49$, and $1.00$ in the four rows of Table~\ref{tab:cond} (raw $0.45$, $-0.02$, $0.53$, and $0.96$; $n{=}20$ in the first two rows), and $0.96$ (raw $67.1$) on the eight-task sequence of Table~\ref{tab:scope}. \compass{} without the critic's level scores $\rho = 1.00$ in the rows of Table~\ref{tab:cond} other than 20k (raw $0.94$, $0.96$, and $0.96$). In the first three rows of Table~\ref{tab:cond}, \compass{} exceeds actor-only protection and BC-distill on $\rho$ and on raw return with seed-paired $P = 1.00$, except against BC-distill at 20k ($P = 0.98$ on $\rho$ and $0.90$ on raw return). At 20k, it also exceeds the variant without the critic's level ($P \ge 0.99$). A further fixed split, $0.80/0.10/0.10$, retains $\rho = 0.42$ (raw $0.34$; $n{=}40$). Among this split and the fixed splits of Table~\ref{tab:fixed-splits}, \compass{} exceeds the $0.90/0.05/0.05$ split ($P = 1.00$), and its difference from the two best splits is not significant (one-sided sign-flip $p \ge 0.06$). With two or three visits of the conflicting and compatible sequences, every method scores $\rho = 1.00$ (raw $0.96$).

\begin{table}[!t]
\centering
{\setlength{\tabcolsep}{3pt}
\small
\begin{tabularx}{\columnwidth}{@{}lCCC@{}}
\toprule
Stored states per task & \compass{} & Actor only & BC-distill \\
\midrule
5{,}000 (92 MB) & 1.00 & 0.91 & 1.05 \\
500 (9.2 MB) & 1.02 & 0.95 & -- \\
100 (1.8 MB) & 0.96 & 0.92 & 0.91 \\
\bottomrule
\end{tabularx}}
\caption{Retention $\rho$ on MinAtar-Perm with one visit per task for different numbers of stored states ($\kappa{=}0.3$, IQM, $n{=}10$; $n{=}20$ at 500). --: not run.}
\label{tab:robust}
\end{table}

\paragraph{Number of stored states.}
To test how many stored states the methods need, Table~\ref{tab:robust} reduces the number of stored states per task from 5{,}000 to 500 and 100 on MinAtar-Perm with one visit per task. With 500 states, $\rho$ and the order of \compass{} and actor-only protection are unchanged, and with 100 states the methods tie.

\paragraph{SAC on Walker.}
In the SAC experiment of Table~\ref{tab:scope}, actor-only protection retains more raw past-task return than the unprotected agent with seed-paired $P = 0.95$, and critic-only protection retains less with $P < 0.01$. For the unprotected agent, policy divergence rises first at 52 of 59 task boundaries, whereas in PPO the critic regresses to value targets that change at the boundary (Section~\ref{sec:account}).

\end{document}